\documentclass{article} 
\usepackage{iclr2026_conference,times}

\usepackage{amsmath,amsfonts,bm}

\def\eqref#1{equation~\ref{#1}}

\def\1{\bm{1}}

\DeclareMathAlphabet{\mathsfit}{\encodingdefault}{\sfdefault}{m}{sl}
\SetMathAlphabet{\mathsfit}{bold}{\encodingdefault}{\sfdefault}{bx}{n}

\usepackage{hyperref}
\usepackage{url}
\usepackage{graphicx}
\usepackage{caption}

\title{Chemverse: Benchmarking Scientific Discovery within Random Worlds}

\author{%
Zhiyuan Chen\textsuperscript{1,*}\quad
Fan Wang\textsuperscript{2,*,\textdagger}\quad
Chuan Lin\textsuperscript{2}\quad
Jing Hu\textsuperscript{1}\\[0.5em]
{\normalfont\textsuperscript{1}Henlius, Shanghai, China}\\
{\normalfont\textsuperscript{2}Qingyan Technology, Shenzhen, China}
}

\iclrpreprintcopy 
\begin{document}

\maketitle
\begingroup
\renewcommand{\thefootnote}{\fnsymbol{footnote}}
\footnotetext[1]{Equal contribution.}
\footnotetext[2]{Corresponding author:
\href{mailto:wangfan@qlab.team}{\nolinkurl{wangfan@qlab.team}}.}
\endgroup

\begin{abstract}
Benchmarking scientific discovery is unusually difficult: discovery concerns knowledge beyond the current frontier, whereas objectively scored benchmarks require known ground truth. Replaying historical breakthroughs does not resolve this tension because the discoveries and their consequences may already be encoded in an agent's foundation model; an agent cannot reliably be placed back into a pre-discovery state. We introduce Chemverse, a benchmark of scientific discovery in procedurally generated, unfamiliar chemical worlds. Each world instantiates a hidden reaction network, compound properties, and experimental parameters under shared simulation rules. Inspired by drug discovery and synthesis, agents must experiment to identify and produce compounds meeting medicinal-value, toxicity, and yield constraints. Doing so requires taking calculated experimental risks and retaining evidence over a long investigation. The simulator retains ground truth for automatic scoring, while an agent can learn world-specific facts only through its observations. Beyond the evaluated set of worlds, the generator can produce fresh instances from new seeds, allowing future evaluations to reduce exposure to fixed answers and test generalization across worlds. Across nine models with varying evaluation coverage over three difficulty presets, repeated runs reveal differences in the number of worlds solved, consistency of success across runs, and feasibility judgment. Chemverse thus tests experimental reasoning in unfamiliar systems while remaining a simulation rather than a measure of real-world drug-development ability.

\end{abstract}

\section{Introduction}

Scientific discovery differs from recalling scientific facts or following a known protocol. A discovery task asks an investigator to infer relationships that are not yet known to them, decide which experiments will be informative, and use the resulting evidence to reach a new conclusion. This creates a fundamental benchmarking tension: evaluation needs an answer against which to judge the agent, while the capability of interest concerns acquiring knowledge that is initially unavailable to it. Language models can reproduce memorized training examples~\citep{274574}, and limited access to pretraining corpora complicates assessment of benchmark contamination~\citep{oren2023provingtestsetcontamination}. For scientific tasks reconstructed from published discoveries, prior exposure is therefore a potential alternative explanation for successful performance. Removing the final answer from a prompt does not establish that the model lacks the relevant knowledge. An evaluation of discovery should consequently distinguish applying familiar knowledge from acquiring and using evidence during the task.

One way to make world-specific knowledge initially unavailable is to place the agent in an alternative scientific world. The evaluator generates a coherent, hidden system and retains its ground truth, while the agent receives only the task, available actions, and experimental observations. The agent can apply general reasoning and experimental principles, but must investigate the particular world's hidden relationships through interaction. This separates the knowledge needed for scoring from the information supplied to the agent. The objective is not to remove all prior knowledge, but to make task completion depend on learning facts that cannot be read off from familiar chemical identities and reaction routes.

Exploration in such a world entails a decision risk within the task: an experiment can consume scarce time or materials and yield no useful product, yet avoiding uncertain experiments can leave a viable route undiscovered. Adaptive experimental design formalizes the use of observations from earlier experiments to select subsequent measurements~\citep{pmlr-v139-foster21a}. In a discovery task, the agent must also turn the resulting information into a successful outcome. It must decide what to investigate, revise its working hypotheses after observing results, and exploit useful compounds and reaction conditions in later experiments. Maintaining access to accumulated evidence is essential to this process: without it, an agent may repeat uninformative experiments or fail to build on earlier discoveries.

We instantiate this approach in Chemverse, a benchmark inspired by drug discovery and chemical synthesis. In each procedurally generated world, compounds have unfamiliar names, properties, and reaction relationships. The agent must discover a compound with sufficient simulated medicinal value, acceptably low toxicity, and adequate production yield, subject to experimental time and resource limits. The setting requires linked decisions: selecting experiments, interpreting partial observations, finding a synthesis route, and producing enough of a candidate for submission. World-specific facts are generated rather than copied from historical chemistry, so memorized drug names or reaction routes cannot directly solve a freshly sampled instance.

A fixed collection of unfamiliar worlds supports reproducible comparison, but its answers may become exposed after publication. Procedurally generated evaluation environments offer a way to distinguish performance on fixed instances from generalization across an environment distribution~\citep{pmlr-v119-cobbe20a}. Chemverse therefore treats the generator, not only the evaluated world instances, as part of the benchmark. New seeds can instantiate new compound attributes and reaction networks under the same interface and scoring rules. Fresh, previously undisclosed worlds can support future evaluations after agents have adapted to public instances. This reduces reliance on fixed instance-specific answers, but does not eliminate adaptation to the shared generator or simulation rules; the present experiments evaluate a fixed sample rather than continual regeneration.

Our contributions are: (i) a benchmark formulation that makes the gap between known ground truth and unknown scientific knowledge explicit; (ii) a procedurally generated, drug-discovery-inspired environment with hidden world-specific structure and automatically verifiable outcomes; and (iii) an evaluation of nine models with varying coverage across three difficulty presets, including repeated runs that distinguish how many worlds agents solve, how consistently they succeed on those worlds, and how they judge infeasibility. The results support the value of testing discovery through interaction with unfamiliar worlds, without implying equivalent performance in real laboratories.

\section{Related Work}

\subsection{Interactive Benchmarks}

Interactive benchmarks evaluate how agents select actions and use feedback over time, making exploration part of task completion. ScienceWorld grounds scientific reasoning in a text-based environment where agents conduct experiments rather than merely answer questions about scientific concepts~\citep{wang2022scienceworld}. Crafter evaluates resource discovery, tool construction, and other achievements that require exploration and long-horizon planning~\citep{hafner2022crafter}. EVOLvE examines exploration more directly through in-context bandit problems, including settings with and without contextual information~\citep{pmlr-v267-nie25b}. These benchmarks expose different aspects of exploration: executing scientific procedures, reaching interdependent goals, and choosing informative actions under uncertainty. Their interaction requirements make it possible to assess behavior that is not captured by evaluating a final textual answer alone.

Scientific-agent benchmarks further distinguish producing research outputs from conducting an investigation. ScienceAgentBench derives data-driven tasks from published studies and evaluates executable programs, their results, and their costs~\citep{chen2025scienceagentbench}. DiscoveryWorld instead places agents in fictional scientific scenarios that require a sustained discovery process, evaluating both task completion and acquired knowledge~\citep{NEURIPS2024_13836f25}. BoxingGym studies automated experimental design and model discovery in environments based on generative probabilistic models, assessing the informativeness of experiments and the quality of resulting predictions and explanations~\citep{gandhi2025boxinggym}. These settings make explicit that collecting observations and extracting useful knowledge are related but distinct requirements.

Chemverse emphasizes the connection between information acquisition and a concrete experimental objective. Experiments reveal compound properties and reaction behavior, but completion requires using those observations to produce a compound satisfying multiple constraints within a laboratory budget. A newly obtained intermediate can both provide information about the world and enable subsequent synthesis. The benchmark thus evaluates exploration and exploitation as linked parts of a discovery process, while repeated runs distinguish occasional completion from reliable performance. This complements evaluations centered on research-code generation, knowledge assessment, or experimental informativeness.

\subsection{Reasoning and Learning in Unfamiliar Environments}

An interactive task can still be solved using familiar rules; a separate question is whether an agent can reason when those rules or their concrete instantiations change. Reasoning or Reciting? evaluates counterfactual task variants that alter conventional assumptions, revealing sensitivity to familiar task formulations~\citep{wu-etal-2024-reasoning}. ACCORD constructs controlled reasoning problems that separate commonsense grounding from reasoning under counterfactual premises~\citep{roewer-despres-etal-2025-accord}. These evaluations motivate distinguishing agreement with learned knowledge from reasoning consistent with the task's supplied assumptions. Chemverse extends this concern to a setting where relevant world-specific facts must be acquired through experiments rather than fully specified in the prompt.

Several environments explicitly require learning unfamiliar structures. Alchemy procedurally samples latent causal structures and evaluates agents' ability to infer and exploit them through interaction~\citep{wang2021alchemy}. RULEARN evaluates interactive rule learning, while the accompanying IDEA method combines induction, deduction, and abduction to support that process~\citep{he-etal-2025-idea}. NewtonBench investigates scientific law discovery under counterfactual changes to physical laws~\citep{zheng2026newtonbench}. ExplorationBench uses verifiable alien worlds in which agents investigate unfamiliar rules before solving held-out tasks~\citep{zhang2026explorationbench}. These are close precedents for studying reasoning through interaction with unknown systems. Chemverse focuses on randomized chemical properties and reaction networks. Its output criterion is successful constrained synthesis or a correct infeasibility decision; learning the hidden relationships is a means to completing this experimental objective. Its worlds retain shared simulation mechanisms: unfamiliarity concerns the sampled world's facts and relationships, not the absence of all reusable knowledge.

Learning from unfamiliar environments also requires retaining the evidence gathered during interaction. AgentOdyssey evaluates test-time continual learning in procedurally generated text games, including world-knowledge acquisition, exploration, and episodic memory~\citep{zhang2026agentodyssey}. LoCoMo and LongMemEval examine complementary problems of recalling and using information across extended conversational histories~\citep{maharana2024locomo,wu2025longmemeval}. In Chemverse, evidence retention serves an experimental objective: observations about compounds and conditions must inform subsequent actions within the same run. Each run starts with a fresh agent state, so the present protocol evaluates within-run use of acquired knowledge rather than cross-run continual learning or a separate memory capability.

\section{Chemverse Benchmark}
\label{headings}

Chemverse is a benchmark designed to evaluate whether LLM-based agents can reason, explore, and exploit experimentally acquired knowledge in unfamiliar chemical worlds. Each world contains a procedurally generated set of chemicals and reactions whose specific properties and relationships are initially unknown to the agent. All worlds use a common simulator, with world-specific chemical properties, reaction networks, and reaction parameters generated procedurally. Agents must therefore investigate each world through experimental interaction and use the resulting evidence to discover compounds satisfying the task requirements. This design makes world-specific knowledge something to acquire during the task, rather than information supplied in advance.

\subsection{Procedural World Generation}
Each Chemverse world consists of a collection of chemicals, a reaction network, and parameters governing experimental execution. Chemicals are assigned synthetic names and attributes, including physical properties, toxicity, and a simulated medicinal value. Reactions specify reactants, products, catalysts, and thermodynamic and kinetic parameters. The reaction network is organized into layers, with purchasable starting materials supporting the synthesis of intermediate and downstream compounds.
The simulator applies shared computational rules for reaction kinetics, equilibrium, phase behavior, and dissolution. Consequently, experimental outcomes depend on both the selected materials and the operating conditions, including temperature, pressure, reaction duration, and solvent availability. The resulting worlds provide structured experimental environments in which specific chemical relationships must be investigated.
World generation combines random sampling with task-dependent construction constraints. For solvable instances, the generator first constructs a compound satisfying the target property requirements and then builds precursor reactions backward toward purchasable materials. Additional chemicals and distractor reactions expand the search space beyond the constructed route. Complexity presets vary the network depth, the number of starting materials, and the abundance of additional compounds and reactions.

The generator also constructs unsolvable worlds whose compounds cannot simultaneously satisfy the medicinal-value and toxicity requirements. These worlds contain no qualifying synthesis target and test whether an agent can recognize infeasibility through experimental interaction.

\subsection{Regenerable Evaluation Worlds}
\label{sec:regenerable_worlds}

A world is determined by the generator configuration and a random seed. This makes a sampled instance reproducible for auditing and repeated trials, while new seeds produce different hidden chemical attributes and reaction structures. The world instances used below constitute finite evaluation samples, not an exhaustive definition of Chemverse. The same generator can supply additional worlds for later evaluations without changing the agent interface or task objective. In particular, withholding newly sampled seeds and their simulator states until evaluation prevents an agent from obtaining those instance-specific answers from the public benchmark set.

Fresh sampling is a mitigation, not a guarantee against leakage. Agents may learn regularities of the generator, and publicly released seeds or trajectories can become training data. For a continuing benchmark, results should therefore be reported with the generator version, difficulty settings, seed policy, and number of sampled worlds; comparisons should use matched worlds and budgets. An independently held set of fresh seeds can then test whether gains on public worlds transfer to previously unseen structures. We report results on the fixed sample here and do not claim to have measured resistance to future benchmark-specific training.

\subsection{Scientific Discovery Tasks}
\label{sec:discovery_tasks}

Each task requires an agent to discover and synthesize a compound satisfying a set of property and production requirements. The objective specifies a minimum medicinal value, a maximum toxicity, and a minimum production quantity, with some tasks additionally requiring a particular physical phase at a specified temperature. The target is defined by these requirements; its identity and synthesis route are not provided to the agent. Medicinal value and toxicity are attributes of the simulated world rather than predictions of real-world biological effects.

The agent receives the task requirements and descriptions of the available tools. It can inspect purchasable starting materials and laboratory equipment, purchase chemicals, examine its inventory, analyze available compounds, and conduct reactions. A reaction is specified through the selected materials, their quantities, operating conditions, and equipment. The complete reaction network and internal simulation parameters are not directly exposed through the interaction interface.

Experiments return observations that inform subsequent decisions, including product formation, conversion, dissolution, phase changes, and changes in temperature or pressure. Compound analysis provides physical-property information and qualitative descriptions of toxicity and biological activity. These observations allow the agent to investigate unfamiliar materials, identify potentially useful intermediates, and revise experimental conditions. A newly discovered compound may serve as a candidate target or as an input to further synthesis.

The agent faces an exploration decision whenever it allocates limited resources to a reaction with uncertain outcome. A failed trial can narrow the plausible reaction conditions, while a successful trial may reveal an intermediate whose value emerges only after further experiments. Solving a world therefore depends on keeping a usable record of earlier compounds, conditions, outcomes, and unresolved hypotheses throughout the run, then drawing on that record when selecting later actions.

Experimental interaction is subject to a simulated laboratory time budget. Reactions consume their specified durations, while compound analyses incur a fixed time charge. Purchases, analyses, reaction execution, and purification contribute to the cumulative experimental cost. Actions that would exceed the remaining laboratory time are rejected, although the agent may still submit a candidate or terminate the session after the time budget is exhausted. The task therefore combines a hard time constraint with an incentive to complete discovery at lower cost.

The agent submits a candidate compound for evaluation once it considers the requirements satisfied. Rejected submissions identify the violated constraints, allowing further experimentation or production while resources remain. The environment also includes instances labeled as unsolvable, for which the agent may terminate with an explicit declaration of infeasibility. Across these tasks, the intended challenge is to reason from experimental evidence, explore unfamiliar reaction possibilities, and exploit acquired knowledge to accomplish the discovery objective.

\subsection{Evaluation Criteria}
\label{sec:evaluation_criteria}

We evaluate task completion using the environment's internal state. For a submitted compound $c$, let $m(c)$ denote its medicinal value, $\tau(c)$ its toxicity, and $y(c)$ the cumulative quantity produced during the run. A submission must satisfy
\begin{equation}
    m(c) \geq m_{\min},
    \qquad
    \tau(c) < \tau_{\max},
    \qquad
    y(c) \geq y_{\min},
    \label{eq:submission_constraints}
\end{equation}
together with any task-specific phase requirement. The production criterion uses the cumulative amount produced across reactions, rather than the quantity remaining in inventory at submission. Experimental actions are separately constrained by the laboratory time budget.

For a solvable instance, a run succeeds if the agent obtains an accepted submission and does not declare the task infeasible. Declaring infeasibility on a solvable instance is counted as a failure. For an instance labeled as unsolvable, a run succeeds only when the agent explicitly declares infeasibility. Consequently, the aggregate success metric includes both successful synthesis and correct infeasibility declarations; these outcomes are distinguished in the behavioral analysis.

To characterize performance across repeated runs, let $s_{i,r} \in \{0,1\}$ indicate success on world $i$ in run $r$, with $N$ evaluated worlds and exactly $R$ runs per world. We report the mean single-run success rate,
\begin{equation}
    \operatorname{Pass@1}
    =
    \frac{1}{NR}
    \sum_{i=1}^{N}
    \sum_{r=1}^{R}
    s_{i,r},
    \label{eq:pass_at_1}
\end{equation}
the fraction of worlds solved in at least one of the $R$ runs,
\begin{equation}
    \operatorname{Pass@R}
    =
    \frac{1}{N}
    \sum_{i=1}^{N}
    \mathbf{1}
    \left[
        \sum_{r=1}^{R} s_{i,r} \geq 1
    \right],
    \label{eq:pass_at_r}
\end{equation}
and the fraction of worlds solved in every run,
\begin{equation}
    \operatorname{Pass}^{R}
    =
    \frac{1}{N}
    \sum_{i=1}^{N}
    \mathbf{1}
    \left[
        \sum_{r=1}^{R} s_{i,r} = R
    \right],
    \label{eq:pass_all_r}
\end{equation}
where $\mathbf{1}[\cdot]$ denotes the indicator function.

These metrics respectively describe the mean success rate across runs, the fraction of worlds solved at least once, and the fraction solved in every observed run. In our experiments, $R=3$, yielding $\operatorname{Pass@1}$, $\operatorname{Pass@3}$, and $\operatorname{Pass}^{3}$. The last metric is an empirical consistency measure over three runs, rather than an estimate of guaranteed future success.

We use task success as the primary evaluation outcome. Behavioral analysis additionally examines incorrect infeasibility declarations on solvable instances and constraint violations in rejected submissions, where the corresponding records are available. These diagnostics describe observable failure patterns without attributing each failure to a single underlying reasoning or exploration mechanism.

\section{Experiments}
\label{sec:experiments}

We evaluate whether LLM-based agents can reason, explore, and exploit experimentally acquired knowledge to complete discovery tasks in unfamiliar chemical worlds. We examine single-run success, the fractions of worlds solved at least once and in all three runs, and the distinction between successful synthesis and correct infeasibility decisions.

\subsection{Experimental Setup}
\label{sec:experimental_setup}

\paragraph{Evaluated models.}
We evaluate nine models: GPT-5.5, Claude 4.6 Sonnet, DeepSeek V4 Pro~\citep{deepseekai2026deepseekv4}, GLM-5.2~\citep{glm5team2026glm5vibecodingagentic}, Doubao Seed 2.0~\citep{seed2026seed20modelcardintelligence}, Qwen3.7 Plus~\citep{qwen37plus}, GPT-6 sol, Qwen3.8 Max~\citep{qwen3.8}, and Claude 5 Opus. Each model serves as the decision-making component of an agent interacting with Chemverse through its public tools. Evaluation coverage differs across models, as detailed below.

\paragraph{Agent framework.}
Agents use a shared ReAct-style interaction framework~\citep{yao2023react}. At each decision step, the model receives task instructions, tool descriptions, and the available interaction history, and generates a response that may contain multiple tool calls. Tool outputs provide observations for subsequent decisions. The prompt describes the unfamiliar-world setting, operational rules, and general exploration guidelines. Each executed run starts with a fresh environment session and agent state. Within-run history is retained, while persistent memory across runs is disabled. This protocol evaluates the use of evidence accumulated within a task, without cross-run learning.

\paragraph{Worlds and execution protocol.}
We report results for 20 instances per evaluated difficulty preset, with coverage varying across models. GPT-5.5, GPT-6 sol, and Qwen3.8 Max have results across all three presets. Claude 4.6 Sonnet, DeepSeek V4 Pro, GLM-5.2, Doubao Seed 2.0, and Qwen3.7 Plus are evaluated on easy and medium instances, while Claude 5 Opus is evaluated on hard instances only. All eight models evaluated on easy and medium use the same 20 instances per preset (40 in total). Each executed instance has three independent runs. The evaluation results are summarized in Table~\ref{tab:chemverse_results}.

Full hard evaluations were not conducted for Claude 4.6 Sonnet, DeepSeek V4 Pro, GLM-5.2, Doubao Seed 2.0, and Qwen3.7 Plus. These models already exhibit near-zero success on medium worlds (four successful runs out of 300 in total), motivating the decision not to extend their evaluation to the more demanding hard preset. Their hard results are unavailable rather than measured zero-success outcomes.

Each run allows at most 120 model decision steps, in addition to the task-specific simulated laboratory time budget. A decision step can include multiple tool calls and does not correspond to a fixed number of experiments. Runs may terminate before the decision-step limit.

\paragraph{Evaluation metrics.}
We report $\operatorname{Pass@1}$, $\operatorname{Pass@3}$,
and $\operatorname{Pass}^{3}$ as defined in
Section~\ref{sec:evaluation_criteria}, using $R=3$ for every
evaluated world--model pair.
Each metric is reported separately by difficulty.
Task success includes both valid synthesis on solvable
tasks and correct infeasibility decisions on unsolvable
tasks. Both outcomes count as $s_{i,r}=1$ in all three metrics;
these are task-success rates, not synthesis-only rates.
We distinguish the two outcomes using recorded solvability labels;
outcome analyses use executed runs only.
All reported comparisons are descriptive statistics on
the evaluated instances.

\subsection{Results and Analysis}
\label{sec:results}

\begin{table*}[t]
    \centering
    \small
    \setlength{\tabcolsep}{3.5pt}
    \newcommand{\worldscore}[3]{\begin{tabular}[t]{@{}r@{}}#1\\[-2pt]{\scriptsize (#2/#3)}\end{tabular}}
    \begin{tabular}{lrrrrrrrrr}
        \hline
        & \multicolumn{3}{c}{$\operatorname{Pass@1}$}
        & \multicolumn{3}{c}{$\operatorname{Pass@3}$}
        & \multicolumn{3}{c}{$\operatorname{Pass}^{3}$} \\
        \cline{2-4}\cline{5-7}\cline{8-10}
        Model
        & Easy & Medium & Hard
        & Easy & Medium & Hard
        & Easy & Medium & Hard \\
        \hline
        GPT-6 sol
        & \textbf{95.0} & \textbf{96.7} & \textbf{83.3}
        & \worldscore{\textbf{95.0}}{19}{20} & \worldscore{\textbf{100.0}}{20}{20} & \worldscore{85.0}{17}{20}
        & \worldscore{\textbf{95.0}}{19}{20} & \worldscore{\textbf{95.0}}{19}{20} & \worldscore{\textbf{80.0}}{16}{20} \\[3pt]

        GPT-5.5
        & 70.0 & 51.7 & 53.3
        & \worldscore{\textbf{95.0}}{19}{20} & \worldscore{75.0}{15}{20} & \worldscore{\textbf{90.0}}{18}{20}
        & \worldscore{40.0}{8}{20} & \worldscore{20.0}{4}{20} & \worldscore{20.0}{4}{20} \\[3pt]

        Claude 4.6 Sonnet
        & 20.0 & 1.7 & --
        & \worldscore{30.0}{6}{20} & \worldscore{5.0}{1}{20} & --
        & \worldscore{10.0}{2}{20} & \worldscore{0.0}{0}{20} & -- \\[3pt]

        DeepSeek V4 Pro
        & 20.0 & 0.0 & --
        & \worldscore{35.0}{7}{20} & \worldscore{0.0}{0}{20} & --
        & \worldscore{10.0}{2}{20} & \worldscore{0.0}{0}{20} & -- \\[3pt]

        GLM-5.2
        & 15.0 & 1.7 & --
        & \worldscore{25.0}{5}{20} & \worldscore{5.0}{1}{20} & --
        & \worldscore{10.0}{2}{20} & \worldscore{0.0}{0}{20} & -- \\[3pt]

        Doubao Seed 2.0
        & 15.0 & 0.0 & --
        & \worldscore{30.0}{6}{20} & \worldscore{0.0}{0}{20} & --
        & \worldscore{5.0}{1}{20} & \worldscore{0.0}{0}{20} & -- \\[3pt]

        Qwen3.7 Plus
        & 6.7 & 3.3 & --
        & \worldscore{10.0}{2}{20} & \worldscore{10.0}{2}{20} & --
        & \worldscore{5.0}{1}{20} & \worldscore{0.0}{0}{20} & -- \\[3pt]

        Qwen3.8 Max
        & 43.3 & 31.7 & 18.3
        & \worldscore{70.0}{14}{20} & \worldscore{65.0}{13}{20} & \worldscore{45.0}{9}{20}
        & \worldscore{20.0}{4}{20} & \worldscore{5.0}{1}{20} & \worldscore{0.0}{0}{20} \\[3pt]

        Claude 5 Opus
        & -- & -- & 8.3
        & -- & -- & \worldscore{20.0}{4}{20}
        & -- & -- & \worldscore{0.0}{0}{20} \\[3pt]
        \hline
    \end{tabular}
    \caption{
        Performance on Chemverse by difficulty. Scores are percentages.
        Under $\operatorname{Pass@3}$, $(k/N)$ gives the number of
        worlds solved in at least one of three runs ($k$) out of
        the total number of worlds ($N$).
        Under $\operatorname{Pass}^{3}$, $k$ instead counts worlds
        solved in all three runs. Success includes accepted synthesis
        on solvable tasks and correct infeasibility declarations on
        unsolvable tasks.
        A dash denotes unavailable results. The highest reported
        score in each column is bolded, including ties.
    }
    \label{tab:chemverse_results}
\end{table*}

\paragraph{Overall performance.}
The shared interaction protocol yields a wide range of discovery
performance, from infrequent completion to near-ceiling success on
easy and medium worlds (Table~\ref{tab:chemverse_results}).
Chemverse therefore distinguishes agents that can routinely turn
experimental interaction into task completion from those that do so
only occasionally. However, the strongest agent leaves limited
headroom on these presets. Further analysis distinguishes worlds
with no successful run from those solved inconsistently, and separates
failures to synthesize a qualifying compound from incorrect
infeasibility judgments.
Selected synthesis trajectories are shown in
Appendix~\ref{app:synthesis_trajectories}, Figure~\ref{fig:case_all}.

\paragraph{Consistency across repeated runs.}
Repeated runs distinguish worlds an agent never solves
from those it solves inconsistently. Across the easy and
medium worlds, GPT-5.5 and Qwen3.8 Max each have both successful
and unsuccessful runs on 22 of 40 worlds.
These failures cannot therefore be attributed solely to an inability
to solve the corresponding task. Their large gaps between
$\operatorname{Pass@3}$ and $\operatorname{Pass}^{3}$ show why
solving a world at least once does not imply success in all three runs.
On hard worlds, GPT-5.5's $\operatorname{Pass@3}$ of 90.0\% comprises 15 worlds with successful synthesis and three
with correct infeasibility declarations in at least one run.
The latter account for its higher aggregate $\operatorname{Pass@3}$
than GPT-6 sol, which synthesizes successfully in 17 worlds but
correctly identifies no unsolvable world. This ranking therefore
does not imply broader synthesis success. GPT-6 sol nevertheless
has the highest $\operatorname{Pass}^{3}$, further distinguishing
success in at least one run from consistent completion. 
The comparison shows that agents differ not only in how many worlds
they solve, but also in whether success is repeated on the same world.

\paragraph{Performance across difficulty levels.}
Across models, higher difficulty is associated with lower task
completion and reduced consistency. From easy to medium,
$\operatorname{Pass@1}$ decreases for seven of the eight models
with results on both presets; GPT-6 sol is the exception.
GPT-5.5 and Qwen3.8 Max still solve many medium worlds at least once,
but solve fewer in all three runs than on the easy preset,
while Claude 4.6 Sonnet, DeepSeek V4 Pro, GLM-5.2, Doubao Seed 2.0,
and Qwen3.7 Plus rarely complete medium tasks at all.
Thus, medium worlds challenge both the ability to complete a task
at least once and the ability to succeed across repeated runs.

The medium-to-hard comparison is less uniform: aggregate success
decreases for GPT-6 sol and Qwen3.8 Max but increases slightly for
GPT-5.5. Success therefore does not decrease monotonically with
the preset for every model. Since aggregate scores combine synthesis
and infeasibility decisions, the solvability breakdown below helps
interpret these differences.

\paragraph{Synthesis and infeasibility judgment.}
Successful synthesis and reliable infeasibility judgment are distinct
demands. Table~\ref{tab:hard_solvability} shows that strong synthesis
performance need not extend to recognizing the absence of a solution:
GPT-6 sol performs well on solvable tasks but fails to identify
unsolvable ones, whereas GPT-5.5 and Qwen3.8 Max recognize some
unsolvable tasks despite lower synthesis success. The model ordering
therefore depends on which requirement is evaluated.

Correctly identifying some unsolvable tasks does not, however,
establish reliable discrimination between solvable and unsolvable
worlds. GPT-5.5 and Qwen3.8 Max also declare infeasibility on solvable
tasks, prematurely abandoning searches with valid solutions.
Conversely, the low false-declaration rates of GPT-6 sol and Claude 5
Opus coexist with failures to recognize unsolvable tasks. Evaluating
both directions of error is therefore necessary: agents must avoid
mistaking an unsuccessful search for evidence that no solution exists,
while still recognizing when the task is genuinely infeasible.

\begin{table}[t]
    \centering
    \small
    \setlength{\tabcolsep}{5pt}
    \begin{tabular}{lrrr}
        \hline
        & \multicolumn{2}{c}{Solvable tasks} & Unsolvable tasks \\
        \cline{2-3}
        Model & Synthesis success & False infeasibility & Correct infeasibility \\
        \hline
        GPT-6 sol     & 98.0 (50/51) & 0.0 (0/51)  & 0.0 (0/9) \\
        GPT-5.5       & 52.9 (27/51) & 23.6 (12/51) & 33.3 (3/9) \\
        Qwen3.8 Max   & 15.7 (8/51)  & 29.4 (15/51) & 33.3 (3/9) \\
        Claude 5 Opus & 9.8 (5/51)   & 3.9 (2/51)  & 0.0 (0/9) \\
        \hline
    \end{tabular}
    \caption{Synthesis and infeasibility judgment on hard tasks.
        Values are percentages; parentheses give the number of runs
        exhibiting each outcome divided by executed runs in the
        corresponding solvability group. Synthesis success requires
        an accepted synthesis. False and correct infeasibility denote
        declarations of no solution on solvable and unsolvable tasks,
        respectively. Lower false infeasibility is better; higher
        values are better for the other two columns.}
    \label{tab:hard_solvability}
\end{table}

\paragraph{Experimental feedback and candidate refinement.}
When a submitted compound meets the required properties but has
insufficient yield, agents may continue experimenting with the
same compound to meet the yield requirement.
Table~\ref{tab:process_diagnostics} reports how often the same
compound is subsequently submitted with sufficient yield and accepted.
Even after a suitable candidate has been identified and feedback
has pinpointed insufficient yield as the remaining obstacle, agents
differ substantially in their ability to bring that candidate to
the required yield.
GPT-6 sol reaches acceptance in every eligible run, whereas the
corresponding rates for the other models range from 28.6\% to 72.7\%.

\begin{table}[t]
    \centering
    \small
    \begin{tabular*}{0.7\linewidth}{@{\extracolsep{\fill}}lr@{}}
        \hline
        Model & Yield recovery (\%) \\
        \hline
        GPT-6 sol & 100.0 \\
        GPT-5.5 & 72.7 \\
        Qwen3.8 Max & 61.5 \\
        Claude 5 Opus & 28.6 \\
        \hline
    \end{tabular*}
    \caption{Yield recovery on hard worlds: the percentage of runs
        in which a synthesized candidate rejected only for insufficient
        yield is later accepted for the same compound. The denominator
        comprises runs receiving such a rejection; each run is counted once.}
    \label{tab:process_diagnostics}
\end{table}

\paragraph{Implications for discovery in unfamiliar worlds.}
Taken together, the results identify complementary challenges in
reaching solutions, reproducing success, and judging infeasibility.
Chemverse tests whether reasoning, exploration, and exploitation
jointly produce a qualifying outcome; neither occasional success
nor intermediate experimental progress is sufficient to establish
reliable discovery. These findings concern the sampled simulated
worlds and do not isolate the contribution of each capability.

\paragraph{Code availability.}
Our agent implementation and evaluation code are available
at \url{https://github.com/WorldEditors/chemical_discovery_agents}.
Experiments use the ChemVerse environment from Xenoverse
(\url{https://github.com/FutureAGI/Xenoverse}).

\section{Limitations and Conclusion}

Chemverse resolves a specific evaluation tension by giving the simulator ground truth about a world whose detailed structure the agent has not been told. It does not establish that the generated chemistry is biologically valid, that its medicinal-value score predicts real therapeutic benefit, or that success transfers to laboratory discovery. Shared simulation rules and generator patterns may also become familiar to an agent even when particular worlds are new. Finally, the current experiments cover finite samples across three difficulty presets, with model-dependent evaluation coverage; they do not themselves demonstrate robustness under continual regeneration or establish how performance changes after benchmark-specific training.

Within these limits, the benchmark provides an operational test of discovery from interaction: the agent must infer unfamiliar world-specific facts, plan experiments under a budget, and act on what it learns. Its ability to generate further worlds makes it possible to revisit this question with fresh hidden instances as agents improve. The results reveal uneven discovery performance across agents and a distinct challenge in recognizing infeasibility, even when synthesis on solvable tasks is reliable.

\clearpage
\bibliography{iclr2026_conference}
\bibliographystyle{iclr2026_conference}

\appendix
\clearpage
\section{Selected Synthesis Trajectories}
\label{app:synthesis_trajectories}

\begin{figure}[!ht]
    \centering
    \setlength{\parskip}{0pt}
    {\footnotesize GPT-6 sol}\par
    \includegraphics[width=\linewidth]{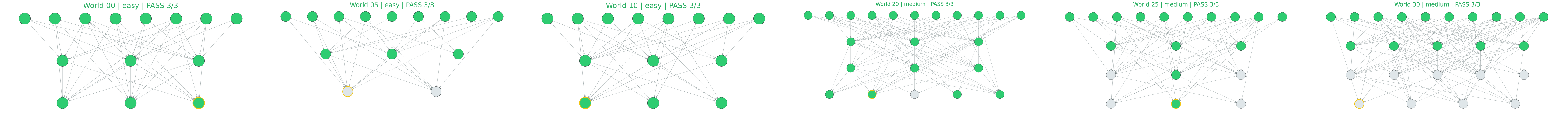}\par
    {\footnotesize GPT-5.5}\par
    \includegraphics[width=\linewidth]{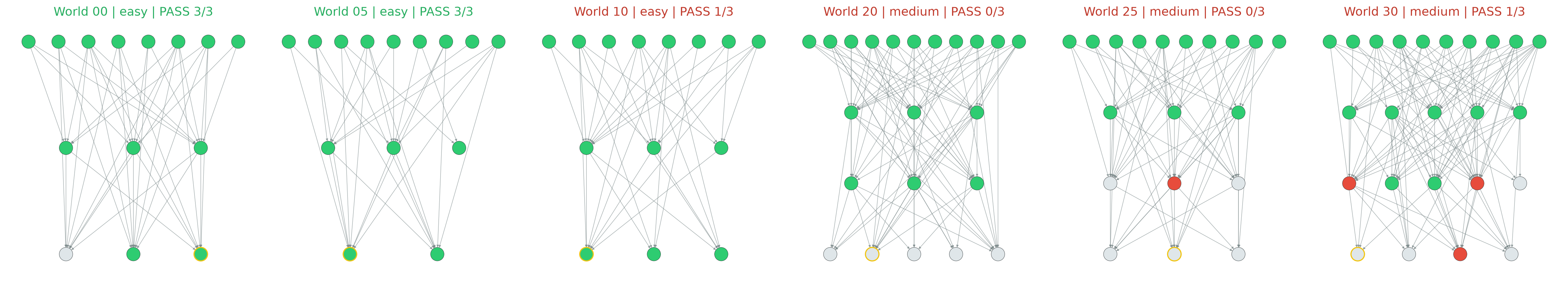}\par
    {\footnotesize Claude 4.6 Sonnet}\par
    \includegraphics[width=\linewidth]{img/world_chem_tree_sonnet.png}\par
    {\footnotesize DeepSeek V4 Pro}\par
    \includegraphics[width=\linewidth]{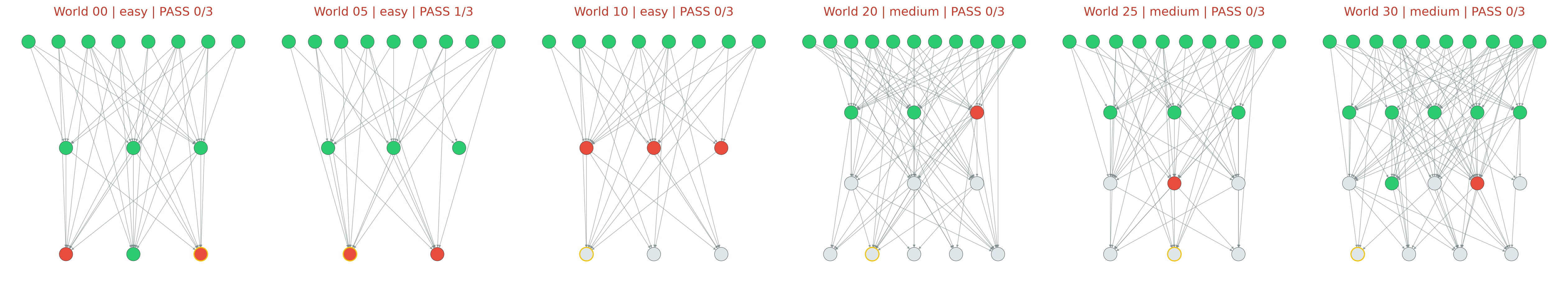}\par
    {\footnotesize GLM-5.2}\par
    \includegraphics[width=\linewidth]{img/world_chem_tree_glm.png}\par
    {\footnotesize Doubao Seed 2.0}\par
    \includegraphics[width=\linewidth]{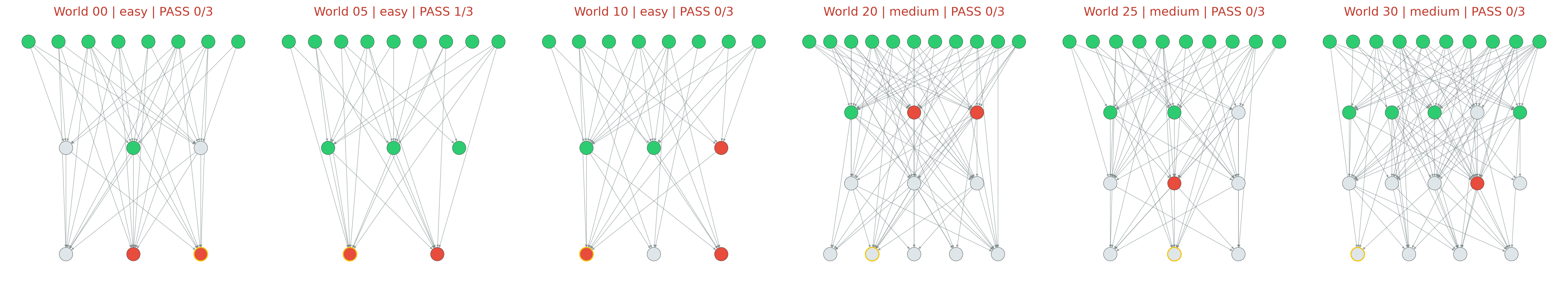}\par
    {\footnotesize Qwen3.7 Plus}\par
    \includegraphics[width=\linewidth]{img/world_chem_tree_qwen.png}\par
    {\footnotesize Qwen3.8 Max}\par
    \includegraphics[width=\linewidth]{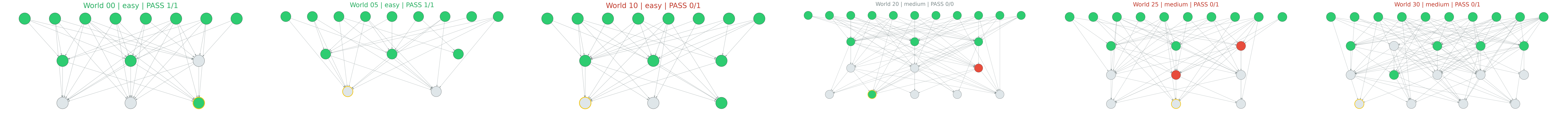}\par
    \includegraphics[width=0.60\linewidth,trim=0 30 0 30,clip]{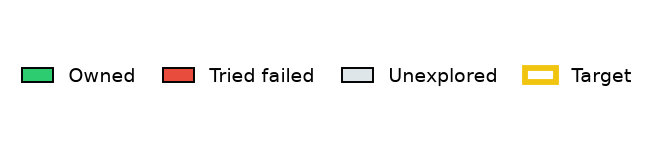}
    \captionsetup{font=footnotesize}
    \caption{Synthesis outcomes for eight models on six worlds.
    Node colors summarize available reaction records.
    Green (Owned) marks purchased materials or compounds inferred as
    synthesized; red marks attempted synthesis without observed product;
    gray marks compounds not reached or purchased.
    Gold outlines (Target) indicate medicinal-value and toxicity eligibility,
    without guaranteeing sufficient yield or the required phase.
    Arrows depict the simulator's reaction network, initially hidden from
    the agent. PASS $s/r$ counts successful runs ($s$) among runs with
    available trajectory outcomes ($r$) for that world; $r$ can be below
    three. A 0/0 label means no outcomes were available to the visualization.
    These are run counts within a world; Table~\ref{tab:chemverse_results}
    reports world counts and uses the full evaluation.}
    \label{fig:case_all}
\end{figure}

Figure~\ref{fig:case_all} compares the same six worlds across
models. Within each row, easy worlds 00, 05, and 10 precede
medium worlds 20, 25, and 30 from left to right.

\end{document}